\documentclass[11pt,a4paper]{article}
\usepackage[margin=0.82in]{geometry}
\usepackage{amsmath,amssymb}
\usepackage{booktabs}
\usepackage{graphicx}
\usepackage{hyperref}
\usepackage{microtype}
\usepackage{xcolor}
\usepackage{tikz}
\usetikzlibrary{arrows.meta,positioning}
\hypersetup{
  colorlinks=true,
  linkcolor=black,
  citecolor=blue!55!black,
  urlcolor=blue!55!black
}

\title{\textbf{Manina-4B-HD-2.0: Pure Native GUI Grounding\\with Coordinate GRPO and Foveated Refinement}}

\author{
  Henry Yuan \qquad Manina AI Research\\
  {\small\texttt{https://huggingface.co/manina-ai/Manina-4B-HD-2.0}}
}
\date{December 2026}

\begin{document}
\maketitle

\begin{abstract}
Attaching custom spatial readout heads to 4-billion-parameter vision-language models (VLMs) breaks compatibility with stock quantized runtimes and complicates multi-platform deployment.
We present \textbf{Manina-4B-HD-2.0}, a pure native single-head grounding model built on \texttt{Qwen/Qwen3.5-4B} using multi-scale three-format supervised fine-tuning (SFT), three-seed tail weight averaging, Coordinate Group Relative Policy Optimization (GRPO), and resolution- and confidence-gated foveated two-pass refinement.
Across six public benchmarks ($12{,}690$ queries) screened for exact and perceptual image overlap, Manina-4B-HD-2.0 achieves $73.58\%$ single-pass and $76.60\%$ AutoZoom accuracy on OSWorld-G-Refined ($76.24\%$ fixed two-pass), $58.63\%$ single-pass and $70.46\%$ fixed two-pass on high-resolution ScreenSpot-Pro, $84.11\%$ single-pass and $86.20\%$ AutoZoom on MMBench-GUI L2, $93.95\%$ single-pass and $94.03\%$ AutoZoom on ScreenSpot-v2 ($95.21\%$ Mobile), and $94.34\%$ ($1{,}200/1{,}272$) on ScreenSpot-v2 in stock \texttt{llama.cpp} \texttt{Q4\_K\_M} ($93.79\%$ in \texttt{Q8\_0}).
We prepare merged safetensors weights, official multimodal GGUF quantizations (\texttt{F16} through \texttt{Q4\_K\_S}) for \texttt{llama.cpp}, Ollama, and LM Studio, and per-sample prediction files for reproducible verification.
\end{abstract}

\section{Introduction}
Graphical user interface (GUI) grounding maps a natural-language target description to pixel coordinates on a screenshot~\cite{cheng2024seeclick,wu2024osatlas}.
Compact 4B models must serve dense high-resolution desktops (such as computer-aided design (CAD) tools, integrated development environments (IDEs), and spreadsheets), unlabeled mobile icons, and standard local runtimes including \texttt{transformers}, \texttt{vLLM}, \texttt{llama.cpp}, Ollama, and LM Studio.
Prior systems address subsets of these constraints: large-scale foundation agents rely on extensive multi-environment infrastructure or closed weights~\cite{zhou2026qwenuiagent}, multi-stage mobile harnesses add multi-step overhead~\cite{wang2026colorgui}, and specialized single-pass grounders depend on external spatial readout heads~\cite{yuan2026maninahd1}.

Removing the external spatial head resolves runtime fragility while supporting high-resolution desktop, web, and mobile grounding from one checkpoint.
In Manina-4B-HD-1.0~\cite{yuan2026maninahd1}, an auxiliary box head at $1{,}280$ visual tokens reached $96.81\%$ on ScreenSpot-v2 Mobile ($94.18\%$ overall, \texttt{support\_kl}) and $96.61\%$ Mobile ($94.34\%$ overall, \texttt{support\_kl\_iou}), but standard GGUF converters dropped the external module and prevented drop-in local quantization.
Manina-4B-HD-2.0 keeps the unmodified causal language-model head (\texttt{lm\_head}) of \texttt{Qwen/Qwen3.5-4B} and focuses training on multi-scale resolution budgeting, coordinate-level reinforcement learning, and gated foveated cropping.

\begin{enumerate}
  \item \textbf{Pure Native Single-Head Architecture} (Section~\ref{sec:arch}): Retaining the unmodified \texttt{lm\_head} of \texttt{Qwen/Qwen3.5-4B} removes custom spatial layers and enables direct conversion to stock \texttt{llama.cpp}, Ollama, and LM Studio GGUF packages across desktop, web, and mobile screens.
  \item \textbf{Multi-Format SFT Soup and Coordinate GRPO} (Section~\ref{sec:train}, Table~\ref{tab:ablation}): We combine three-format coordinate supervision (tool-call, refusal-aware point, and structured JSON box), three-seed tail weight averaging~\cite{wortsman2022soups}, and online Coordinate GRPO~\cite{shao2024deepseekmath} with reverse Kullback--Leibler (KL) regularization and validation-selected weight interpolation~\cite{wortsman2022wiseft}.
  \item \textbf{Transparent Multi-Mode and Stock GGUF Evaluation} (Section~\ref{sec:eval}, Tables~\ref{tab:main}--\ref{tab:gguf}): We evaluate single-pass and AutoZoom across all six benchmarks ($12{,}690$ queries), fixed two-pass on the three desktop/hard suites, and end-to-end stock \texttt{llama-server} GGUF execution on all $1{,}272$ ScreenSpot-v2 items and $200$ Midscene items.
\end{enumerate}

\section{Architecture and Method}
\label{sec:method}

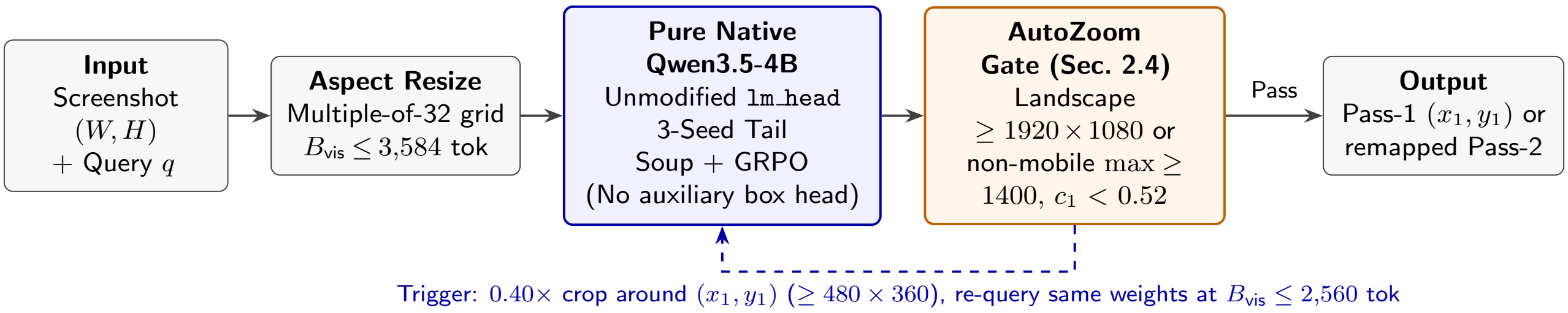
\begin{figure}[t]
\centering
\resizebox{\textwidth}{!}{%
\begin{tikzpicture}[
  font=\sffamily\footnotesize,
  box/.style={draw=black!75, rounded corners=3pt, align=center, inner sep=5pt, minimum height=1.2cm, fill=gray!6},
  hi/.style={draw=blue!65!black, thick, rounded corners=3pt, align=center, inner sep=5pt, minimum height=1.2cm, fill=blue!6},
  gate/.style={draw=orange!75!black, thick, rounded corners=3pt, align=center, inner sep=5pt, minimum height=1.2cm, fill=orange!8},
  arr/.style={-{Stealth[length=2.2mm]}, thick, draw=black!75}
]
\node[box, text width=2.3cm] (in) {\textbf{Input}\\Screenshot $(W,H)$\\+ Query $q$};
\node[box, right=0.5cm of in, text width=2.6cm] (res) {\textbf{Aspect Resize}\\Multiple-of-32 grid\\$B_{\text{vis}}\!\le\!3{,}584$ tok};
\node[hi, right=0.5cm of res, text width=3.4cm] (vlm) {\textbf{Pure Native Qwen3.5-4B}\\Unmodified \texttt{lm\_head}\\3-Seed Tail Soup + GRPO\\(No auxiliary box head)};
\node[gate, right=0.5cm of vlm, text width=3.2cm] (gate) {\textbf{AutoZoom Gate (Sec.~\ref{sec:zoom})}\\Landscape $\ge\!1920\!\times\!1080$ or\\non-mobile $\max\!\ge\!1400,\, c_1\!<\!0.52$};
\node[box, right=1.15cm of gate, text width=2.5cm] (out) {\textbf{Output}\\Pass-1 $(x_1,y_1)$ or\\remapped Pass-2};

\draw[arr] (in) -- (res);
\draw[arr] (res) -- (vlm);
\draw[arr] (vlm) -- (gate);
\draw[arr] (gate) -- node[above=2pt, font=\sffamily\scriptsize]{Pass} (out);
\draw[arr, dashed, blue!65!black] (gate.south) -- ++(0,-0.55) -| node[pos=0.25, below, font=\sffamily\scriptsize]{Trigger: $0.40\times$ crop around $(x_1,y_1)$ ($\ge 480\times 360$), re-query same weights at $B_{\text{vis}}\le 2{,}560$ tok} (vlm.south);
\end{tikzpicture}%
}
\caption{\textbf{Manina-4B-HD-2.0 inference and training pipeline.} A single unmodified \texttt{Qwen/Qwen3.5-4B} checkpoint handles desktop, web, and mobile screenshots without auxiliary spatial modules. Pass~1 emits normalized coordinates and geometric-mean digit confidence $c_1$; the deterministic gate in Section~\ref{sec:zoom} triggers a $0.40\times$ crop only on high-resolution landscape desktops or low-confidence non-mobile frames, returning either Pass~1 or the remapped Pass~2 point.}
\label{fig:arch}
\end{figure}

\subsection{Pure Native Single-Head Design}
\label{sec:arch}
Manina-4B-HD-2.0 removes the external spatial readout head used in Manina-4B-HD-1.0~\cite{yuan2026maninahd1} and relies exclusively on the unmodified autoregressive \texttt{lm\_head} of \texttt{Qwen/Qwen3.5-4B}.
Before training, a diagnostic probe of unmodified \texttt{Qwen/Qwen3.5-4B} using its native \texttt{computer\_use} tool-call prompt at $B_{\text{vis}} = 3{,}584$ visual tokens scored $59.33\%$ single-pass and $72.00\%$ fixed two-pass on a 300-item ScreenSpot-Pro subset, and $95.01\%$ on ScreenSpot-v2 Mobile ($99.31\%$ text, $89.10\%$ icon; $N=501$).
Preserving this unmodified backbone avoids custom attention masks and external regression layers, ensuring that the merged checkpoint loads directly in standard \texttt{transformers}, \texttt{vLLM}, \texttt{llama.cpp}, Ollama, and LM Studio.

\subsection{Multi-Scale Visual Budgeting and Three-Format Supervision}
\label{sec:train}
Each input screenshot of size $(W, H)$ is resized to multiple-of-32 dimensions $(W', H')$ with upscaling capped at $2.0\times$ such that $(W'/32)(H'/32) \le B_{\text{vis}}$.
During training, $B_{\text{vis}}$ is sampled according to interface density: $\{2048, 2560, 3584\}$ for desktop frames, $\{1536, 2560, 3072\}$ for web pages, and $\{1280, 1920, 2560\}$ for mobile screens.
All coordinates use a normalized $[0, 1000]$ integer grid.

Training queries are formatted into three schemas so a single checkpoint supports agent tool calls, refusal detection, and structured JSON clients without cross-format interference:
\begin{itemize}
  \item \textbf{Tool-Call Click (65\%)}: Official \texttt{computer\_use} \texttt{left\_click} call emitting \texttt{[cx, cy]}.
  \item \textbf{Refusal-Aware Point (15\%)}: Point string \texttt{[cx,cy]} when the target is present and \texttt{[-1,-1]} when absent; absent-target items appear exclusively in this schema so negative examples do not suppress clicks under positive tool-call prompts.
  \item \textbf{Structured JSON Box (20\%)}: Plain JSON \texttt{\{"bbox\_2d":\,[x1,\,y1,\,x2,\,y2]\}} for OpenAI-compatible servers.
\end{itemize}
Cross-entropy loss is masked ($-100$) over system, image, user, and assistant prefix tokens so gradients update only on coordinate tokens and closing tags.
In the exported configuration, \texttt{longest\_edge = 3670016} ($3{,}584$ visual tokens) is set in \texttt{preprocessor\_config.json} and \texttt{enable\_thinking = false} is set by default in \texttt{chat\_template.jinja}.

\subsection{Multi-Seed Tail Weight Soup and Coordinate GRPO}
Supervised fine-tuning trains three independent low-rank adaptation (LoRA) runs ($r=64, \alpha=128$ across language-model projections and visual merger layers; cosine decay from $\text{lr}=9\times 10^{-6}$, effective batch size $16$, $850$ steps per seed).
Over the final $45\%$ of steps, each run maintains a running tail-averaged adapter sampled every $20$ steps; the three final adapters are then uniformly averaged into a single SFT weight soup~\cite{wortsman2022soups}.

Token-level cross-entropy penalizes off-center coordinate digits uniformly even when the predicted point lands inside the ground-truth box.
We therefore apply $220$ steps of online Coordinate GRPO~\cite{shao2024deepseekmath} initialized from the SFT soup, following verifiable-reward reinforcement fine-tuning practices in GUI grounding agents~\cite{zhou2026qwenuiagent,wang2026colorgui}.
During GRPO, we intentionally shift the refusal-aware point share from $15\%$ to $20\%$ (sampling $65\%$ tool-call, $20\%$ refusal-aware point, and $15\%$ JSON box) to provide extra negative-target rollouts.
For each query (effective batch $4$, learning rate $2.5\times 10^{-6}$), the policy draws $G=6$ stochastic rollouts ($T=0.75, p=0.95$) scored by a geometric reward:
\begin{equation}
  R(\hat{p}, b) = \mathbf{1}[\hat{p} \in b] + 0.30 \exp\!\left(-\frac{\|\hat{p} - c(b)\|_2}{1.5\,\mathrm{diag}(b)}\right),
\end{equation}
with $R = -0.5$ for unparseable responses and $R = +1.0$ ($-0.5$) for true (false) \texttt{[-1,-1]} refusals.
Zero-variance groups ($\sigma_R < 10^{-3}$) are skipped; remaining advantages are normalized as $A_i = (R_i - \mu_R)/(\sigma_R + 10^{-4})$ and optimized with Schulman $k_3$ reverse-KL anchoring ($\beta = 0.04$) to the frozen SFT soup:
\begin{equation}
  \mathcal{L}_{\text{GRPO}} = -\frac{1}{G}\sum_{i=1}^{G} A_i \log \pi_{\theta}(y_i \mid x) + \beta\, D_{\text{KL}}^{k_3}\!\left(\pi_{\theta} \,\|\, \pi_{\text{ref}}\right).
\end{equation}
Following WiSE-FT~\cite{wortsman2022wiseft}, we sweep interpolation weights among the base model, SFT soup, and GRPO checkpoint on a held-out validation split (Table~\ref{tab:ablation}) using the composite validation score ($0.85\cdot\text{pos\_acc} + 0.15\cdot\text{ref\_acc}$). The uninterpolated GRPO adapter achieves the highest composite score ($62.688$; $73.75\%$ positive accuracy) and is merged into standard BF16/FP32 safetensors weights.

\subsection{Resolution- and Confidence-Gated Foveated Refinement}
\label{sec:zoom}
High-resolution desktop screens compress small toolbar icons even at $3{,}584$ visual tokens.
Given Pass-1 prediction $\hat{p}_1$ and the geometric-mean token probability $c_1$ over generated coordinate digits, our deterministic \textbf{AutoZoom} gate crops a $0.40\times$ local region (minimum $480\times 360$ pixels) centered on $\hat{p}_1$ and runs a second forward pass with the same weights at $B_{\text{vis}} \le 2{,}560$ visual tokens if either condition holds: (i) the frame is a high-resolution landscape desktop ($W \ge 1920$, $H \ge 1080$, $W > H$), or (ii) $c_1 < 0.52$ on a non-mobile screenshot with $\max(W, H) \ge 1400$.
A mobile guard blocks AutoZoom on mobile-aspect inputs so standard phone screens remain single-pass.
In contrast, our fixed \textbf{2-Pass} mode bypasses both the mobile guard and confidence threshold and unconditionally applies the $0.40\times$ second pass on every item in the three desktop/hard evaluation suites.

\section{Data Hygiene and Benchmark Screening}
All training and validation examples come strictly from public GUI grounding corpora and internal synthetic collections.
Prior to SFT and GRPO, we screened training images against all six evaluation suites---ScreenSpot-v2~\cite{wu2024osatlas}, ScreenSpot-Pro~\cite{li2025screenspotpro}, OSWorld-G-Refined~\cite{xie2025osworldg}, MMBench-GUI L2~\cite{wang2025mmbenchgui}, UI-Vision~\cite{nayak2025uivision}, and Midscene Grounding Benchmark v1.19.0---using exact SHA-256 hashing and 64-bit perceptual dHash filtering (Hamming distance $\le 5$), removing exact and near-duplicate screens before training.

\section{Experiments}
\label{sec:eval}

\subsection{Evaluation Protocol}
All PyTorch evaluations run deterministically with greedy decoding ($T = 0$, \texttt{do\_sample=False}) on the single merged 4B checkpoint at $B_{\text{vis}} = 2{,}560$ for ScreenSpot-v2 and $B_{\text{vis}} = 3{,}584$ for the other five benchmarks.
All six suites ($12{,}690$ queries) are evaluated in both \texttt{1-Pass} and \texttt{AutoZoom}; fixed \texttt{2-Pass} is additionally evaluated on OSWorld-G-Refined, ScreenSpot-Pro, and UI-Vision.
On refusal-bearing suites (OSWorld-G-Refined and Midscene-200), queries use the refusal-aware point schema, where \texttt{[-1,-1]} is parsed as a refusal prediction (\texttt{pt=null}) with no post-hoc threshold tuning.

\begin{table}[t]
\centering
\resizebox{\textwidth}{!}{%
\begin{tabular}{lccccccc}
\toprule
\textbf{Model / Mode} & \textbf{Params} & \textbf{OSW-G} & \textbf{SS-Pro} & \textbf{MMB-L2} & \textbf{UI-Vis} & \textbf{Mid-200} & \textbf{SS-v2} \\
 &  & (564) & (1,581) & (3,594) & (5,479) & (200) & (1,272) \\
\midrule
Qwen3.5-4B$^{\ast}$~\cite{zhou2026qwenuiagent} & 4B & 62.0 & 59.1 / 60.3 & 83.4 & 32.6 & --- & 94.3 \\
GUI-Owl-1.5-4B-Instruct~\cite{zhou2026qwenuiagent} & 4B & 68.4 & 66.8 / 75.6 & 83.2 & --- & --- & 93.2 \\
ZoomOnce-4B~\cite{zhou2026qwenuiagent} & 4B & 73.1 & 66.2 & 87.6 & 40.2 & --- & 95.2 \\
GTA1-7B~\cite{zhou2026qwenuiagent} & 7B & 67.7 & 50.1 & 78.5 & --- & --- & 92.4 \\
GUI-Owl-1.5-8B-Instruct~\cite{zhou2026qwenuiagent} & 8B & 69.3 & 71.1 / 77.8 & 82.5 & --- & --- & 93.7 \\
MAI-UI-8B~\cite{zhou2026qwenuiagent} & 8B & 72.9 & 65.8 / 70.9 & 88.8 & 40.7 & --- & 95.2 \\
MAI-UI-32B~\cite{zhou2026qwenuiagent} & 32B & 75.0 & 67.9 / 73.5 & 91.3 & 47.1 & --- & 96.5 \\
Qwen-UI-Agent-4B~\cite{zhou2026qwenuiagent} & 4B & 70.5 & 67.8 / 74.0 & 87.9 & 51.6 & --- & 94.9 \\
Qwen-UI-Agent-35B-A3B~\cite{zhou2026qwenuiagent} & 35B-A3B & 74.6 & 76.1 / 80.2 & 92.0 & 65.9 & --- & 96.7 \\
\midrule
Manina-4B-HD-1.0 (\texttt{support\_kl}, 1{,}280 tok)~\cite{yuan2026maninahd1} & 4B & --- & --- & --- & --- & --- & 94.18 \\
Manina-4B-HD-1.0 (\texttt{support\_kl\_iou}, 1{,}280 tok)~\cite{yuan2026maninahd1} & 4B & --- & --- & --- & --- & --- & 94.34 \\
\midrule
\textbf{Manina-4B-HD-2.0 (1-Pass)} & \textbf{4B} & 73.58 & 58.63 & 84.11 & 42.18 & 61.50 & 93.95 \\
\textbf{Manina-4B-HD-2.0 (AutoZoom)} & \textbf{4B} & \textbf{76.60} & \textbf{70.46} & \textbf{86.20} & 44.77 & \textbf{63.50} & \textbf{94.03} \\
\textbf{Manina-4B-HD-2.0 (Fixed 2-Pass)} & \textbf{4B} & 76.24 & \textbf{70.46} & --- & \textbf{45.83} & --- & --- \\
\midrule
\textit{AutoZoom Pass-2 Trigger Rate (\%)} & --- & \textit{69.68} & \textit{100.0} & \textit{55.51} & \textit{49.72} & \textit{39.00} & \textit{31.68} \\
\bottomrule
\end{tabular}%
}
\caption{\textbf{Six-benchmark comparison ($12{,}690$ queries total) separating \texttt{1-Pass}, \texttt{AutoZoom}, and fixed \texttt{2-Pass} modes.} Columns: OSW-G = OSWorld-G-Refined, SS-Pro = ScreenSpot-Pro (no-zoom / zoom-in where reported), MMB-L2 = MMBench-GUI L2, UI-Vis = UI-Vision, Mid-200 = Midscene Grounding Benchmark v1.19.0, SS-v2 = ScreenSpot-v2. The first nine rows reproduce Zhou et al.~\cite{zhou2026qwenuiagent}, Table~8 ($^{\ast}$re-evaluated by Zhou et al.). Only ScreenSpot-Pro explicitly distinguishes no-zoom from zoom-in; protocols may differ across reports. Manina-4B-HD-1.0~\cite{yuan2026maninahd1} evaluated ScreenSpot-v2 at $1{,}280$ visual tokens with an auxiliary box head.}
\label{tab:main}
\end{table}

\subsection{Main Six-Benchmark Results}
Table~\ref{tab:main} places Manina-4B-HD-2.0 alongside nine baselines reproduced from Zhou et al.~\cite{zhou2026qwenuiagent} (Table~8) and Manina-4B-HD-1.0~\cite{yuan2026maninahd1}.
On \textbf{OSWorld-G-Refined} ($564$ queries), Manina-4B-HD-2.0 reaches $73.58\%$ in \texttt{1-Pass} ($415/564$), $76.60\%$ with \texttt{AutoZoom} ($432/564$; $69.68\%$ Pass-2 trigger rate; $428/510 = 83.92\%$ positive, $4/54 = 7.41\%$ refusal), and $76.24\%$ in fixed \texttt{2-Pass} ($430/564$).
One pass ($73.58\%$) exceeded the reported Qwen-UI-Agent-4B ($70.5\%$) and ZoomOnce-4B ($73.1\%$) scores while falling below MAI-UI-32B ($75.0\%$) and Qwen-UI-Agent-35B-A3B ($74.6\%$); both AutoZoom ($76.60\%$) and fixed two-pass inference ($76.24\%$) exceeded all four.
On \textbf{high-resolution ScreenSpot-Pro} ($1{,}581$ queries), one pass scored $58.63\%$, below Qwen3.5-4B ($59.1\%$) and ZoomOnce-4B ($66.2\%$), while fixed two-pass refinement (and AutoZoom, triggering on $100.0\%$ of frames) reached $70.46\%$.
Our one-pass and two-pass scores trailed the corresponding Qwen-UI-Agent-4B no-zoom ($67.8\%$) and zoom-in ($74.0\%$) scores by $9.17$ and $3.54$ percentage points, respectively.
On \textbf{MMBench-GUI L2} ($3{,}594$ queries across six platforms), Manina-4B-HD-2.0 reaches $84.11\%$ \texttt{1-Pass} and $86.20\%$ \texttt{AutoZoom} ($55.51\%$ trigger rate), exceeding GUI-Owl-1.5-4B-Instruct ($83.2\%$) and GUI-Owl-1.5-8B-Instruct ($82.5\%$) while trailing Qwen-UI-Agent-4B ($87.9\%$).
On \textbf{UI-Vision} ($5{,}479$ queries), it reaches $42.18\%$ \texttt{1-Pass}, $44.77\%$ \texttt{AutoZoom} ($49.72\%$ trigger rate), and $45.83\%$ fixed \texttt{2-Pass} (Basic $54.12\%$, Functional $52.77\%$, Spatial $31.89\%$).
On \textbf{Midscene-200 v1.19.0}, it reaches $61.50\%$ \texttt{1-Pass} and $63.50\%$ \texttt{AutoZoom} ($39.00\%$ trigger rate; $126/185 = 68.11\%$ positive, $1/15 = 6.67\%$ refusal).
On \textbf{ScreenSpot-v2} ($1{,}272$ queries), it reaches $93.95\%$ \texttt{1-Pass} and $94.03\%$ \texttt{AutoZoom} ($31.68\%$ overall trigger rate; per-sample logs confirm $0/501$ mobile coordinates altered, $30/334$ desktop altered, and $369/437$ web altered), with $95.21\%$ Mobile, $95.21\%$ Desktop, and $91.76\%$ Web.

\subsection{Validation Sweep and Per-Domain Breakdown}
Table~\ref{tab:ablation} reports the WiSE-FT validation sweep used for checkpoint selection alongside the final full-suite benchmarks.
On the held-out validation split, three-seed tail-SWA SFT raises positive accuracy from $65.62\%$ (base zero-shot) to $73.12\%$ (composite $62.152$), and Coordinate GRPO raises positive validation accuracy further from $73.12\%$ to $73.75\%$ (composite $62.688$), outperforming interpolated candidates (\texttt{grpo\_wise\_0.50} and \texttt{grpo\_base\_0.80}, both $73.12\%$, composite $62.152$; refusal accuracy remained $0.0\%$ across all candidates on this split).

\begin{table}[t]
\centering
\small
\resizebox{\textwidth}{!}{%
\begin{tabular}{lccccc}
\toprule
\textbf{Checkpoint Candidate} & \textbf{Val Pos (\%)} & \textbf{Val Ref (\%)} & \textbf{Val Comp} & \textbf{SS-Pro 1P / 2P} & \textbf{OSW-G 1P / AZ} \\
\midrule
Base (\texttt{Qwen/Qwen3.5-4B}, zero-shot) & 65.62 & 0.0 & 55.777 & 59.33$^{\dagger}$ / 72.00$^{\dagger}$ & --- \\
3-Seed SFT Soup (\texttt{sft\_soup\_1.00}) & 73.12 & 0.0 & 62.152 & --- & --- \\
SFT Soup + WiSE-FT (\texttt{sft\_wise\_0.75}) & 71.25 & 0.0 & 60.562 & --- & --- \\
GRPO + WiSE-FT (\texttt{grpo\_wise\_0.50}) & 73.12 & 0.0 & 62.152 & --- & --- \\
GRPO + Base Mix (\texttt{grpo\_base\_0.80}) & 73.12 & 0.0 & 62.152 & --- & --- \\
\textbf{Coordinate GRPO (Final, \texttt{grpo\_1.00})} & \textbf{73.75} & 0.0 & \textbf{62.688} & \textbf{58.63 / 70.46} & \textbf{73.58 / 76.60} \\
\bottomrule
\end{tabular}%
}
\caption{\textbf{WiSE-FT validation sweep for checkpoint selection.} Val Pos, Val Ref, and Val Comp report positive click accuracy, refusal accuracy, and composite score ($0.85\,\text{pos} + 0.15\,\text{ref}$). $^{\dagger}$Base zero-shot ScreenSpot-Pro was measured on a 300-item subset; the final row uses the full $1{,}581$-item ScreenSpot-Pro and $564$-item OSWorld-G-Refined suites.}
\label{tab:ablation}
\end{table}

Table~\ref{tab:domains} lists exact per-domain splits across all six suites (rounded directly from exact hit/total ratios).
On ScreenSpot-Pro, fixed two-pass gains over single-pass rank in order as OS ($+13.78$ points), Dev ($+13.71$), CAD ($+12.64$), Office ($+11.74$), Creative ($+11.44$), and Scientific ($+7.87$), lifting Office to $83.9\%$ and Scientific to $72.0\%$.
On MMBench-GUI L2 (AutoZoom), accuracy is highest on Android ($93.4\%$) and iOS ($91.8\%$), followed by Web ($87.7\%$), macOS ($85.4\%$), Windows ($78.5\%$), and Linux ($73.6\%$).

\begin{table}[t]
\centering
\small
\resizebox{\textwidth}{!}{%
\begin{tabular}{llcc}
\toprule
\textbf{Benchmark} & \textbf{Sub-Domain Splits} & \textbf{1-Pass (\%)} & \textbf{AutoZoom / 2-Pass (\%)} \\
\midrule
ScreenSpot-Pro (1,581) & CAD / Creative / Dev / OS / Office / Sci & 54.4 / 52.8 / 56.2 / 55.1 / 72.2 / 64.2 & 67.0 / 64.2 / 69.9 / 68.9 / 83.9 / 72.0 \\
OSWorld-G-Refined (564)$^{\ddagger}$ & Text / Elem / Layout / Fine \,|\, Pos (510) / Ref (54) & 80.1 / 76.6 / 66.7 / 41.7 \,|\, 80.6 / 7.4 & 83.1 / 79.3 / 79.2 / 41.7 \,|\, 83.9 / 7.4 \\
MMBench-GUI L2 (3,594) & Android / iOS / Web / macOS / Win / Linux & 93.1 / 91.5 / 86.2 / 82.1 / 75.7 / 67.4 & 93.4 / 91.8 / 87.7 / 85.4 / 78.5 / 73.6 \\
UI-Vision (5,479) & Basic / Functional / Spatial & 52.5 / 49.7 / 25.8 & 54.1 / 52.8 / 31.9 (Fixed 2-Pass) \\
Midscene-200 (200) & Mobile / Web \,|\, Pos (185) / Ref (15) & 66.0 / 57.0 \,|\, 65.9 / 6.7 & 66.0 / 61.0 \,|\, 68.1 / 6.7 \\
ScreenSpot-v2 (1,272) & Mobile (Txt / Icn) / Desktop / Web & 95.2 (99.0 / 90.0) / 94.9 / 91.8 & 95.2 (99.0 / 90.0) / 95.2 / 91.8 \\
\bottomrule
\end{tabular}%
}
\caption{\textbf{Per-domain accuracy breakdown across all six public benchmarks} (exact hit/total ratios rounded directly to one decimal place, greedy $T=0$). $^{\ddagger}$The four semantic categories on OSWorld-G-Refined (\texttt{Text}, \texttt{Elem}, \texttt{Layout}, \texttt{Fine}) cover $555/564$ queries (including $45$ refusal items); the remaining $9$ queries are labeled refusal, totaling $54$ absent-target items and $510$ positive items.}
\label{tab:domains}
\end{table}

\subsection{Stock \texttt{llama.cpp} GGUF Quantization Verification}
Because Manina-4B-HD-2.0 contains no custom modules, standard \texttt{convert\_hf\_to\_gguf.py} exports both the language decoder and vision projector (\texttt{mmproj-F16.gguf}, $642$\,MB) without modification.
Table~\ref{tab:gguf} reports end-to-end evaluation through stock \texttt{llama-server} (\texttt{/v1/chat/completions}, greedy $T=0$, \texttt{mmproj-F16.gguf}) across all $1{,}272$ ScreenSpot-v2 queries.
Under the primary \texttt{computer\_use} prompt ($B_{\text{vis}}=2{,}560$), \texttt{Q4\_K\_M} ($2.7$\,GB) hits $1{,}200/1{,}272$ ($94.34\%$, five more hits than PyTorch BF16 \texttt{1-Pass} at $1{,}195/1{,}272$) and \texttt{Q8\_0} ($4.3$\,GB) hits $1{,}193/1{,}272$ ($93.79\%$, two fewer hits), both with $100.0\%$ valid tool calls; \texttt{Q8\_0} also achieves $118/200$ ($59.0\%$) on Midscene-200 (\texttt{computer\_use}) and $105/200$ ($52.5\%$) under JSON \texttt{bbox\_2d} (\texttt{Q4\_K\_M} was not evaluated on Midscene-200).
The lower scores in the bottom three rows reflect changing \emph{both} the prompt schema (JSON \texttt{bbox\_2d} scored by box center) and the visual token budget ($1{,}280$ vs.\ $2{,}560$), rather than quantization degradation alone; within the JSON \texttt{bbox\_2d} rows, \texttt{F16} and \texttt{Q8\_0} record the same overall score ($1{,}111/1{,}272 = 87.34\%$, with small Desktop/Web differences) and \texttt{Q4\_K\_M} drops by $1.57$ points ($1{,}091/1{,}272 = 85.77\%$).

\begin{table}[t]
\centering
\small
\resizebox{\textwidth}{!}{%
\begin{tabular}{lrccccc}
\toprule
\textbf{Runtime / Quantization} & \textbf{Size} & \textbf{Prompt \& Budget} & \textbf{Valid} & \textbf{Mobile (501)} & \textbf{Desk / Web} & \textbf{SS-v2 All (1,272)} \\
\midrule
PyTorch BF16 (1-Pass Ref.) & 8.7 GB & \texttt{computer\_use} ($2{,}560$) & --- & 95.21\% (477) & 94.91 / 91.76\% & 93.95\% (1,195) \\
\midrule
\textbf{Manina-4B-HD-2.0-Q8\_0} & 4.3 GB & \texttt{computer\_use} ($2{,}560$) & \textbf{100.0\%} & 94.41\% (473) & \textbf{95.51} / 91.76\% & 93.79\% (1,193) \\
\textbf{Manina-4B-HD-2.0-Q4\_K\_M} & 2.7 GB & \texttt{computer\_use} ($2{,}560$) & \textbf{100.0\%} & \textbf{95.21\%} (477) & \textbf{95.51 / 92.45\%} & \textbf{94.34\% (1,200)} \\
\midrule
Manina-4B-HD-2.0-F16 & 8.1 GB & JSON \texttt{bbox\_2d} ($1{,}280$) & 99.92\% & 88.02\% (441) & 90.72 / 83.98\% & 87.34\% (1,111) \\
Manina-4B-HD-2.0-Q8\_0 & 4.3 GB & JSON \texttt{bbox\_2d} ($1{,}280$) & 99.92\% & 88.02\% (441) & 91.02 / 83.75\% & 87.34\% (1,111) \\
Manina-4B-HD-2.0-Q4\_K\_M & 2.7 GB & JSON \texttt{bbox\_2d} ($1{,}280$) & 97.80\% & 87.03\% (436) & 90.12 / 81.01\% & 85.77\% (1,091) \\
\bottomrule
\end{tabular}%
}
\caption{\textbf{End-to-end stock \texttt{llama-server} GGUF evaluation across all $1{,}272$ ScreenSpot-v2 items} using \texttt{mmproj-F16.gguf} and greedy decoding ($T=0$). Comparing top and bottom blocks changes both prompt format and visual budget ($2{,}560$ vs.\ $1{,}280$). Within the primary \texttt{computer\_use} protocol, \texttt{Q4\_K\_M} recorded five more hits than BF16 ($1{,}200$ vs.\ $1{,}195$).}
\label{tab:gguf}
\end{table}

\section{Limitations and Discussion}
\begin{enumerate}
  \item \textbf{High-Resolution Single-Pass Gap}: On ScreenSpot-Pro, single-pass accuracy ($58.63\%$) trails fixed two-pass foveated refinement ($70.46\%$) by $11.83$ points, and our one-pass and two-pass scores trail Qwen-UI-Agent-4B ($67.8\%$ no-zoom / $74.0\%$ zoom-in) by $9.17$ and $3.54$ points, respectively. At $3{,}584$ visual tokens, small desktop icons span less than one merged visual patch, so foveated cropping recovers most of the gap via a second forward pass at $\le 2{,}560$ visual tokens.
  \item \textbf{Mobile Icon Tradeoff vs.\ Manina-4B-HD-1.0}: At $2{,}560$ visual tokens, Manina-4B-HD-2.0 achieves $95.21\%$ on ScreenSpot-v2 Mobile ($90.05\%$ Icon), trailing Manina-4B-HD-1.0 \texttt{support\_kl} ($96.81\%$ Mobile, $93.36\%$ Icon at $1{,}280$ tokens) by $1.60$ points overall and $3.32$ points on icons (and \texttt{support\_kl\_iou} at $96.61\%$ Mobile, $92.89\%$ Icon by $1.40$ and $2.84$ points). Removing the mobile-specialized head trades these icon points for broad desktop coverage and drop-in GGUF deployment.
  \item \textbf{Low Threshold-Free Refusal Recall}: Although positive grounding is high on OSWorld-G-Refined ($428/510 = 83.92\%$) and Midscene-200 ($126/185 = 68.11\%$), threshold-free \texttt{[-1,-1]} refusal accuracy remains low ($4/54 = 7.41\%$ and $1/15 = 6.67\%$). Calibrating negative-target abstention without hurting positive click recall remains an open problem.
  \item \textbf{Spatial Relational Grounding and Ablation Scope}: On UI-Vision, Basic ($54.12\%$ fixed 2-Pass) and Functional ($52.77\%$) grounding outperform Spatial relational queries ($31.89\%$), which require comparing multiple regions across a screen. In addition, our base ScreenSpot-Pro probe used a 300-item subset rather than all $1{,}581$ items, and intermediate SFT-only and GRPO-only checkpoints were compared on the held-out validation split rather than all six test suites; full identical-sample ablations are left for follow-up work.
\end{enumerate}

\section{Conclusion}
Manina-4B-HD-2.0 demonstrates that a pure native single-head \texttt{Qwen/Qwen3.5-4B} model trained with multi-scale three-format SFT soup, Coordinate GRPO, and gated foveated refinement delivers strong cross-platform GUI grounding alongside unmodified GGUF portability.
With one 4B checkpoint, it reaches $73.58\%$ \texttt{1-Pass} / $76.60\%$ \texttt{AutoZoom} / $76.24\%$ fixed \texttt{2-Pass} on OSWorld-G-Refined, $58.63\%$ \texttt{1-Pass} / $70.46\%$ fixed \texttt{2-Pass} on ScreenSpot-Pro, $84.11\%$ \texttt{1-Pass} / $86.20\%$ \texttt{AutoZoom} on MMBench-GUI L2, $42.18\%$ \texttt{1-Pass} / $45.83\%$ fixed \texttt{2-Pass} on UI-Vision, $61.50\%$ \texttt{1-Pass} / $63.50\%$ \texttt{AutoZoom} on Midscene-200, and $94.34\%$ ($1{,}200/1{,}272$) on ScreenSpot-v2 in stock \texttt{llama.cpp} \texttt{Q4\_K\_M} ($93.79\%$ in \texttt{Q8\_0}).
Merged safetensors weights, official multimodal GGUF quantizations, and per-sample prediction files are prepared for public release and reproducible evaluation.

\bibliographystyle{plain}
\bibliography{references}
\end{document}